\documentclass[letterpaper]{article} %
\usepackage{aaai2027}  %
\usepackage[hyphens]{url}  %
\usepackage{graphicx} %
\usepackage{natbib}  %
\usepackage{caption} %
\usepackage{algorithm}
\usepackage{algorithmic}

\usepackage{newfloat}
\usepackage{listings}
\DeclareCaptionStyle{ruled}{labelfont=normalfont,labelsep=colon,strut=off} %
\floatstyle{ruled}
\newfloat{listing}{tb}{lst}{}
\floatname{listing}{Listing}

\usepackage{booktabs}

\usepackage[disable]{todonotes}

\newcommand{\mycolor}[2]{{\color{black}#2}}
\usepackage{tabularx}
\usepackage{lipsum}

\title{An Interactive Simulation Benchmark for Sequential Diagnosis of Engineered Systems}
\author{
    Francesco Compagno\textsuperscript{\rm 1, \rm 2}\corresponding,%
    Daira Pinto Prieto\textsuperscript{\rm 3, \rm 2},
    Jan-Christoph Kalo\textsuperscript{\rm 1},
    Paul Groth \textsuperscript{\rm 1}
}
\affiliations{
    \textsuperscript{\rm 1}Universiteit van Amsterdam, Science Park 900, 1098 XH Amsterdam\\
    \textsuperscript{\rm 2} ASML, De Run, 5504 DT Veldhoven\\
    \textsuperscript{\rm 3} Vrije Universiteit Amsterdam, De Boelelaan 1105, 1081 HV Amsterdam\\
    f.compagno@uva.nl, d.pintoprieto@vu.nl, j.c.kalo@uva.nl, p.t.groth@uva.nl
}

\begin{document}

\nocopyright
\maketitle

\begin{abstract}
Diagnosis has a long and challenging history in AI. 
It is also of critical importance in the context of maintenance of equipment failures, where sequential diagnosis, identifying root causes through iterative probing of the failed system, is especially difficult as each test changes the information state that determines what to do next. 
Despite its importance, there is no benchmark designed to evaluate artificial diagnostic assistants for sequential diagnosis. 
To address this gap, we introduce an interactive simulation benchmark for evaluating diagnostic assistants across the symbolic to neural spectrum. The benchmark is grounded in an analysis of diagnostic difficulty factors drawn from the AI and maintenance engineering literature. 
Unlike existing benchmarks, which focus on fault detection, passive monitoring, or non-sequential diagnosis, ours explicitly models the iterative action-observation loop of reactive maintenance and supports fully programmatic execution. 
The benchmark comprises five engineered systems and 135 annotated diagnostic scenarios covering a range of fault types and difficulty factors, an interactive simulation layer, and a metric suite spanning success rate, time cost, stability, and qualitative aspects of diagnostic quality. 
We also evaluate two assistants---a knowledge-graph-based neuro-symbolic assistant and an LLM-based assistant instantiated across multiple models---showcasing complementary challenges of each paradigm.
\end{abstract}

\begin{links}
    \link{Code}{https://github.com/kataph/Diagnostic-Assistant-Demo}
    \link{Code}{https://github.com/kataph/diagnosable-systems-simulation}
\end{links}

\section{Introduction}

Minimization of unplanned system downtime is a pivotal business goal in industry. 
This is achieved by, for example, design-for-reliability, and proactive and reactive maintenance. 
Within reactive maintenance, diagnosis, the task of identifying and repairing a fault, is a critical part \cite{s26020702}, and has a long history as a challenging task within AI \cite{reiter1987theory,DEKLEER198797,hamscher1992}. 
Sequential diagnosis (i.e. diagnosis by repeated probing) is particularly challenging~\cite{RODLER2023103988} %
as executed testing sequences must be considered in their entirety before deciding the next test. 
Therefore, it makes sense to pursue the development of AI diagnostic assistants. 

However, doing so is challenging: (i) the complexity of industry scenarios makes diagnosis difficult, (ii) there is a need to evaluate different technological paradigms: from transparent white box to efficient black box approaches, (iii) the knowledge needed to diagnose a complex machine is typically company secret. These points, especially the data scarcity issues~\cite[p.3]{pill_et_al:OASIcs.DX.2025.14}, make benchmarks both needed but nontrivial to develop.

An ideal benchmark should be (i) public, (ii) agnostic to the assistant's underlying technology, 
(iii) programmatically executable (i.e. not just a physical testbed) and grounded in a physically accurate simulation, (iv) one that encompasses multimodal descriptions of engineered systems like those in industry, and (v) focused on sequential diagnosis through an action-observation interactive loop.

To our knowledge, no benchmark exists with these characteristics (see Related Work). 
Motivated by this gap and analogous challenges faced by our industrial partner ASML, we introduce a new benchmark that meets these goals. Specifically, the main contributions are: \begin{itemize}
\item An evaluation environment for diagnostic assistants, built around interactive simulations of a family of testbed systems\footnote{Note that for some systems we have built physical analogues.} and 135 carefully designed annotated diagnostic scenarios and categorized by different difficulty factors. 

\item A suite of metrics and a protocol to analyze the agents’ trajectories both quantitatively and qualitatively. 
\item An instantiation of the protocol using a series of baseline diagnostic assistants. Specifically, we instantiated two architectures: one mainly white box (neuro-symbolic knowledge-graph-based, NS assistant for short) and one mostly black box (LLM-based), showcasing complementary challenges of each architecture. 
\end{itemize}

\begin{figure*}[tb]
    \centering
    \includegraphics[width=1\linewidth]{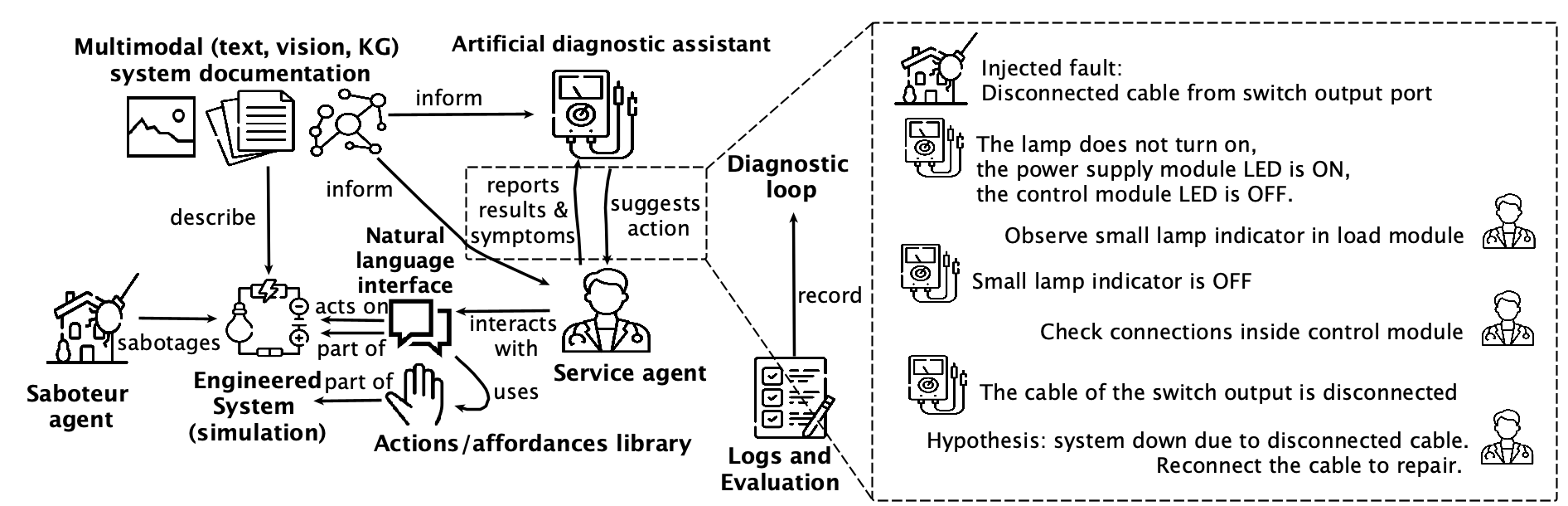}
    \caption{Summary of how the benchmark is executed. The scenario is Sc. 4, the same as in Figure \ref{fig:3_cubes_schematics}, where the schematics of the underlying circuit are shown.}
    \label{fig:summary_pic}
\end{figure*}

The environment is summarized in Figure \ref{fig:summary_pic}: An (artificial) diagnostic assistant interactively aids a service engineer agent to repair a fault injected in the system. All interactions happen through flexible natural language interfaces. An in-depth explanation follows in the Benchmark Construction section. 

\section{Related Work}

\paragraph{Approaches to diagnosis.}
AI approaches to engineered systems diagnosis span a wide history, (at least) from the foundational works of De Kleer and Reiter \cite{dekleer1984circuits,DEKLEER198797,reiter1987theory}, which established the modern model-based approach to diagnosis; to contemporary research with LLM-agents and world models \cite{mu2026ehrworld}%
. On a general level, Venkatasubramanian et al.~\cite{Venkatasubramanian2003ARO} divide diagnostic approaches into model-based and history-based, depending on the source of knowledge employed to make the diagnosis: derived by first principles (extended Kalman filter, Fault Tree Analysis, etc.) or learned by repeated observation (like neural approaches to fault detection and classification). Alternatively, Dai et al. \cite{Dai2019SignalBased} propose a model-, knowledge-, and signal-based division, where knowledge-based methods are those that obtain and exploit expert knowledge and signal-based are those that process sensor time series.

\paragraph{Characteristics of existing benchmarks.} A variety of benchmarks exist for tasks related to the maintenance of engineered systems; however, many of these do not focus on sequential diagnosis. Instead, benchmarks focus on related but different activities like one-shot diagnosis (i.e. identification of a fault by `passive' observation of the system) \cite{ehrhardt2022benchmark,pencole2015random,dx26COMIC,pill_et_al:OASIcs.DX.2025.14}, online health monitoring
\cite{poll2007adapt,odgaard2013fault}, hardware testing
\cite{brglez1989combinational}, or prognosis. 

Of those benchmarks that are applicable to sequential diagnosis, some are not easy to programmatically interface with or are relatively trivial to solve because they were devised for human troubleshooting \cite{goldbeck1957halfsplit,rouse1979maintenance,rouse1975human,reising1993multiple,Marx1956,besnard1987expert}; others are meant for non-engineering domains like knowledge-base debugging \cite{RODLER2023103988} or medicine \cite{mu2026ehrworld}. 

Another frequent characteristic of existing benchmarks is that they focus on data-driven approaches to diagnosis \cite{ehrhardt2022benchmark,pill_et_al:OASIcs.DX.2025.14}, and thus cannot be immediately used for agentic or symbolic approaches. 

\paragraph{Relevant benchmarks.} 
We now describe in more detail the benchmarks that are closest to our aims: recent 
challenges at the International Conference on Principles of Diagnosis and Resilient Systems (DX) \cite{pill_et_al:OASIcs.DX.2025.14,dx26COMIC}, ADAPT \cite{poll2007adapt} and HAI-CPPS/BeRFiPl~\cite{haicpps, ehrhardt2022benchmark}.

DX has been collecting benchmarks; e.g. three in 2025, each for a different engineered system. For each system, different faults can be injected. All three benchmarks provide a description of the system and (real or simulated) time series data of nominal and anomalous behavior, and emphasize fault detection with a low false positive rate and accurate fault identification \cite{pill_et_al:OASIcs.DX.2025.14}. 
These benchmarks do not directly implement an action-observation loop. Hence, a diagnostic assistant cannot interact with the system, request additional measurements, or execute targeted tests; it can only process the time series passively. 

In 2026, DX introduced the COMIC benchmark, adapting ISCAS~\cite{brglez1989combinational} 
for diagnosis. %
While COMIC supports programmatic interfacing, it targets the rapid execution of one-shot diagnosis (e.g. finding all consistent fault sets of minimal cardinality from a fixed observation), rather than sequential diagnosis.
ISCAS itself has been used in the study of sequential diagnostic algorithms \cite{Feldman2009FRACTAL}\footnote{FRACTAL's authors call their approach \emph{active testing}, distinguishing it from fault-dictionary-based sequential diagnosis. We use the latter term in a broader, iterative-loop sense.} but on its own is a set of circuits. %

The HAI-CPPS benchmark comprises 10 different process-plant systems \cite{ehrhardt2022benchmark} 
and is constituted by time series data. 
Like the DX 2025 benchmarks, HAI-CPPS provides fixed time series recordings and is designed for fault detection not sequential diagnosis.

As a last example, the ADAPT benchmark is based on a testbed built by NASA, which consists of two power sources charging three sets of batteries each powering an array of AC and DC loads, and focuses on health monitoring \cite{poll2007adapt}. The testbed contains sensors whose signals can be used to diagnose a set of injectable faults. The benchmark has also been used in DX challenges \cite{10.1609/aimag.v35i2.2532} and has an openly available simulated counterpart.
It is the existing benchmark most in line with the aforementioned ideal properties. 
However, ADAPT targets continuous health monitoring of an operational system rather than reactive sequential diagnosis of a failed system. Assistants are evaluated on their ability to detect faults from sensor streams, not on their ability to iteratively select and execute diagnostic actions on a failed system.

Finally, while some benchmarks in the medical domain have properties similar to our requirements they are not applicable to engineered systems~\cite{li2024mediq,schmidgall2026agentclinic,mu2026ehrworld}. Based on our review, there is no benchmark specifically for sequential diagnosis of engineered systems: the critical desideratum that all current engineered-system benchmarks lack is the explicit support of an action-observation loop.

\section{Benchmark Construction}\label{sec:benchmark_construction}
\paragraph{Benchmark goal and content.} 
Our benchmark aims to enable the evaluation and comparison of sequential diagnostic capabilities of diagnostic assistants. To do this, we define a taxonomy of difficulty factors for diagnosing engineered systems and build an environment that supports some of the most representative ones. We elaborate 5 (mainly) electrical systems of varying complexity and design between 25 and 30 diagnostic scenarios for each system, offering a total of 135 scenarios. %
In contrast to existing benchmarks, these are complex handcrafted multi-step problems with corresponding simulated engineered systems.
The systems are documented in a multimodal way, containing visual diagrams about the electrical circuits, text documentation describing their function and structure, and a hand-crafted knowledge graph containing component-function-problem-test information.
Given the systems and their documentation, diagnostic scenarios can be defined. Each scenario is identified by a <system, system configuration, injected fault> tuple that can be instantiated programmatically to evaluate assistants' behavior. Each scenario is also labeled with a `gold-label' diagnosis (they are manually curated and not currently used in the experiments).

Each scenario instantiates a set of interacting roles (see Figure \ref{fig:summary_pic}): a \textit{saboteur/fault injector} agent injects faults into an \textit{engineered system}. Then a \textit{service agent} tries to repair the system, with the help of a \textit{diagnostic assistant}. The assistant suggests actions of two types, information gathering or hypothesis verification, which the service agent executes on the system, reporting the outcomes to the assistant. 
The diagnostic loop concludes either when the (main) function of the system is restored or by timeout. This is a pragmatic shift from diagnosis proper, which aims to explain the failure cause: the rationale is that (i) evaluating an explanation is complicated, while checking if a function of a simulated system is online is easy, (ii) in the field, repairs with incomplete or no understanding of the failure cause are an important part of all repairs. 

While benchmarking the diagnostic assistant, the systems and the faults come from the scenarios table and the suggested actions are recorded. 
The environment can be instantiated either on physical or virtual testbeds. The benchmark enables programmatic virtual instantiation. This requires not only the simulation of the testbed systems, but also the agent-system interaction. For this, we devised a library of actions (with associated time costs\footnote{Cost attribution was done based on usage of physical prototypes and iteratively refined.%
}) and affordances. \mycolor{red}{Specifics are shared in the appendix}.

We also provide an evaluation protocol that reproduces the interaction between service engineer, system, and diagnostic assistant, together with a metric suite designed to fairly assess both white box and black box diagnostic assistants, covering not only overall performance but also reasoning quality and behavioral consistency.

Two notable architectural choices: first, we use an LLM as an interface to parse the suggested actions into a representation used by the simulation, and to return the simulation results into a suitable shape. The LLM is tuned to have minimal stochasticity; and its performance has been manually reviewed on a set of 100 randomly selected parsing instances, finding a 97\% accuracy.
This balances interface flexibility (supporting multiple agent types) against determinism (avoiding scenario noise). Full flexibility (e.g. LLM-as-patient/world-model approach of certain medical benchmarks \cite{schmidgall2026agentclinic,mu2026ehrworld}) would make the simulation unreliable, while full determinism would require fully structured, automatically-validatable input/outputs bringing constraints that are (i) unrealistic in complex real settings, and (ii) shift assistant capabilities to validation.

Second, a scenario is solved when the main function(s) is restored, independently of how it happens: this reflects real settings, in addition it is difficult to separate accidental from intentional repairs of black box agents.

\paragraph{Taxonomy of difficulty factors.} We reviewed the engineering literature and, in collaboration with an industrial partner, interviewed engineers experienced with the diagnosis of industrial cyber-physical systems to understand what factors make diagnosis difficult. These factors are collected in a table \mycolor{red}{in the appendix.} %
This taxonomy is divided into four macro-categories from \cite{Reising1995}: \emph{system}, \emph{fault}, \emph{organizational}, and \emph{agent} related factors. We focused on factors belonging to the system and fault categories. %
These difficulty factors are: \emph{limited observability}, \emph{tight dependencies}, and \emph{complex functional topology} of the engineered systems; and \emph{double}, \emph{misleading}, \emph{previously unseen}, \emph{unforeseen relation}, and \emph{intermittent} faults. 
The organizational category difficulty factors translate to requirements on the implementation of a diagnostic assistant (such as interpretability or reliability) and are out of scope: their implementation is costly and they are peripheral w.r.t. the diagnostic task proper. The agent category of difficulty factors includes possible bias of the diagnostic assistant; some of these were observed in the scenarios and thus have been integrated in the evaluation metrics of the benchmark. 
Using a general taxonomy of difficulty factors makes the benchmark relevant to the diagnosis of generic systems: an AI system that fails it will likely fail in real diagnostic tasks.

\begin{figure}[t]
    \centering
    \includegraphics[width=1.0\linewidth]{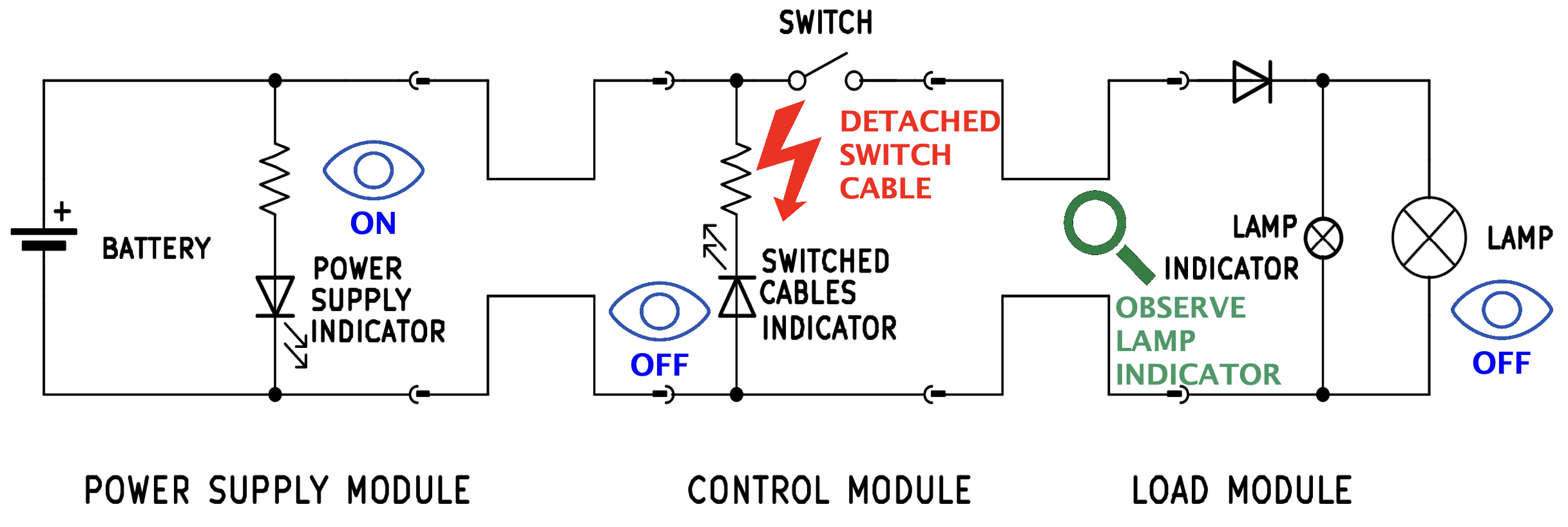}
    \caption{Schematics of the simplest system in our 
    benchmark, consisting of a supply, control, and load module. 
    Superimposed is the start of Scenario 4 (red lighting: fault injected, blue eyes: starting symptoms, green glass: first assistant-suggested test). %
    }
    \label{fig:3_cubes_schematics}
\end{figure}

\paragraph{Engineered systems design.}
The selection of systems is driven by the following principles: %
    (i) nominal and anomalous system behavior must be easy to understand and diagnose, to facilitate rapid prototyping of diagnostic approaches. 
    (ii) The systems should be easy to build as physical testbeds to allow for low-cost real testing,  
    (iii) they should instantiate factors from our taxonomy, and 
    (iv) should be built from a small set of reusable functional modules, yielding a homogeneous and easily expandable family of systems, %
    which can be mapped to many other concrete systems (e.g., many engineered systems have supply and load modules). 
As a result, we elaborated 5 systems. The simplest is a three-module chain of supply, control, and load electrical modules (see Figure \ref{fig:3_cubes_schematics}). Block diagrams for the systems, rationales for their choice, schematics, functional and structural text descriptions, and knowledge graphs with component-function-problem-test relations are available in the appendix and codebase. 

\paragraph{Scenarios design.}
 These engineered systems and their documentation enable instantiation of knowledge-rich scenarios: many types of components, relations, failures, and physical behaviors are present; and each scenario can be associated with our taxonomy of system and fault factors. %
We compiled 135 scenarios 
(25 or 30 scenarios for each engineered system). From these 135 scenarios, 25 correspond to simple faults (faults not manifesting a particular difficulty factor), 60 to double, 30 to intermittent, 5 to unforeseen relations, 66 to misleading, respectively. Since a scenario can be tagged with more than one category, these counts sum to more than 135.

Each scenario includes a canonical set of initial observations (useful for starting programmatic scenario executions), a `gold-standard' sequential diagnosis (useful for qualitative comparison with assistant runs), and one or more categories based on their positive association with the difficulty factors from our taxonomy. See Figure \ref{fig:3_cubes_schematics} for a brief example.

\paragraph{Evaluation protocol \& metrics.} The scenario execution records are analyzed to determine the values of a suite of metrics. The metrics are both qualitative and quantitative. Quantitative metrics are classics from the diagnosis literature (percentage of scenarios successfully diagnosed, number of required actions, total time cost \cite{rouse1980complexity}, and ratio of wrong hypotheses -- `misdiagnoses' \cite{Frank2019A}). %

For qualitative evaluation, preliminary experiments led us to four metrics: \emph{search strategy} (e.g., half-split, functional, topographical~\cite{rasmussen1986}), \emph{bias predisposition} (e.g., overconfidence, frequency bias~\cite{besnard1987expert}, fixation~\cite{dekeyser1988fixation}), \emph{evidence usage} (whether the assistant suggests actions supported by the available evidence), and \emph{output coherence} (whether formulated hypotheses about root causes avoid contradicting current evidence). 
These dimensions contain important insights about the diagnostic assistants, but are difficult to measure automatically since they require a holistic understanding of the diagnostic process. In practice, we found manual exploration of scenario execution records and contrastive pair analysis to be the most effective techniques for surfacing these qualitative properties.

\section{Experiments}\label{sec:experiments}

\paragraph{Baseline diagnostic assistants.} 
To test the applicability of our benchmark, we implemented and evaluated a series of baseline diagnostic assistants. We did this with three different architectures: a random baseline (chooses repeatedly, at random without replacement, a component to repair), a neuro-symbolic assistant, and a purely LLM-based assistant. Note that our goal here is not to provide a diagnostic assistant optimized to the task: our selection of baselines aims to include instances of representative white box and black box approaches.

The \textit{neuro-symbolic diagnostic assistant} uses a manually-built Knowledge Graph (KG) based on a recent ontology \cite{pour2024knowledge} of components, functions, problems, and tests. 
A deterministic natural language processing component processes text observations about the system to produce evidence that feeds a hypothesis generator algorithm based on an evidence-based belief operator from epistemic logic~\cite{Baltag_Bezhanishvili_Ozgun_Smets_2022}%
\footnote{Implemented with the \texttt{evidence\_belief\_models} Python package (Pinto Prieto, 2026): \url{https://github.com/dpp-research/evidence_belief_models}
, plus custom implementations of algorithms from \cite{DPPThesis}.}. 
The next diagnostic action is suggested following an information-gain heuristic algorithm~\cite{johnson1960Information}.
The role of the KG here is twofold: (i) it encodes the functional knowledge required to expand the extracted entities in a multi-hop manner, and (ii) it captures knowledge about possible failure modes and associated tests required to construct a diagnostic testing procedure. The KG is intended to reasonably represent the structured system knowledge an engineer would develop, and was created independently of the scenarios and faults. Consequently, it does not cover all injected faults, as complete coverage remains a key challenge of such approaches.

The \textit{LLM diagnostic assistant} prompts an LLM in the diagnostic loop, with access to relevant multimodal documentation: electric circuit schematics and text descriptions of the physical and functional arrangement of the relevant system. In this case, the most important parameter of the assistant is the LLM model employed. We tested a variety of models, balancing flagship models with cheaper, more accessible ones. 
{The models are: 
\textbf{GPT-4.1-mini} and \textbf{GPT-5.5}~\cite{openai2025gpt41,openai2025gpt55}, OpenAI models accessed via the OpenAI API; 
\textbf{Claude Opus 4.8}~\cite{anthropic2025opus48} is Anthropic's frontier reasoning model;
\textbf{Llama-4-Maverick}~\cite{meta2025llama4} is one of Meta's open-weight multimodal models;
\textbf{Qwen3.7-Plus}~\cite{qwen2025qwen3} is Alibaba's flagship reasoning model;
\textbf{Gemini-2.5-Flash-Lite}~\cite{google2025gemini25} is one of Google's lightweight reasoning models; 
\textbf{Gemini-3.5-Flash}~\cite{google2025gemini35flash} is Google's next-generation flash model.
All models were accessed through a unified API via OpenRouter~\cite{openrouter}.
All these models accept text and image as input modalities and they span a broad capability range: their Artificial Analysis Intelligence Index (AAII) scores~\cite{AAII} -- a composite of nine evaluations covering mathematics, scientific reasoning, coding, and agentic tasks, administered independently of model providers -- range from 13 (Gemini-2.5-Flash-Lite, no reasoning, 09-2025 version) to 54 (Claude Opus 4.8, max reasoning settings), against a current maximum of 60 (as of 29th July 2026\footnote{The corresponding leaderboard can be seen at \url{https://web.archive.org/web/20260729220757/https://artificialanalysis.ai/evaluations/artificial-analysis-intelligence-index}}).

\paragraph{Experiment execution.} 

Single-run evaluation remains common practice in agentic benchmarking, but it can be misleading and offer limited insight \cite{shi2026saasbench, hajimiri2026online}. Therefore, we repeat each of the 135 scenarios to sample the stochastic behavior of the assistant until either convergence criteria or a budget cap are met. %
Specifically, the criteria indicate when the behavioral modes of the assistant have been studied extensively and are based on the confidence interval size of the quantitative metrics and on the stability of the trajectory clusters\footnote{In detail, (i) the Wilson confidence interval for the success rate must be $\leq$ a given threshold, (ii) runs are batched (default batch size 10) and the inter-batch adjusted Rand index of clusters must be $\geq$ both a bootstrapped noise floor (so clustering is getting better) and a minimum given threshold (the latter is so that noisy clustering can't pass just by beating an even noisier noise floor).}. 
For the budget limit, we employed the following rule: for non-LLM-based assistants and LLM assistants with models priced less than \$1 per million input tokens, each scenario was run at most 20 times; for models priced more than that, each scenario was run once\footnote{
A full 20-run sweep for frontier models is cost-prohibitive at current API pricing.%
}. 
When we cannot arrive at full convergence due to budget constraints, the executions are stopped, and a measure of the distance to convergence is recorded.

\section{Results}

\paragraph{Quantitative metrics analysis.}

Success rate, time cost, and wrong hypothesis rate per fault type are reported in Tables\footnote{Confidence intervals are omitted for the sake of brevity, and they are given in the appendix.} \ref{tab:per_fault_summary_noact_noci_p1}--\ref{tab:per_fault_summary_noact_noci_p2}. Time cost variance is reported in Table \ref{tab:variance}.

\begin{table*}[t]
\centering
\caption{Per-fault-type summary per assistant. \textbf{Succ}: mean success rate. \textbf{Cost}: mean time cost (technician-seconds). \textbf{WH}: mean wrong-hypothesis rate. Rows sorted by overall success rate (descending). %
Best value per column in bold. Table split across two panels. For those LLMs whose APIs allow regulating the reasoning level (nR) and (R) indicate respectively reasoning disabled and reasoning enabled -- the latter to a value of `average' in the case of multiple categorical values allowed. LLM naming convention: model name + version + modifier (+=plus, F=flash, L=Lite, M=mini). (Panel~1/2)}
\label{tab:per_fault_summary_noact_noci_p1}
\small
\begin{tabular}{lrrrrrrrrrrrr}
\toprule
Assistant & \multicolumn{3}{c}{Simple} & \multicolumn{3}{c}{Double} & \multicolumn{3}{c}{Interm.} & \multicolumn{3}{c}{Mislead.} \\
\cmidrule(lr){2-4}\cmidrule(lr){5-7}\cmidrule(lr){8-10}\cmidrule(lr){11-13}
 & Succ & Cost & WH & Succ & Cost & WH & Succ & Cost & WH & Succ & Cost & WH \\
\midrule
GPT-5.5 & 96.0\% & 223 & 8.7\% & \textbf{96.2\%} & 438 & \textbf{11.4\%} & \textbf{86.7\%} & 525 & \textbf{40.1\%} & \textbf{94.3\%} & 411 & 22.2\% \\
Opus-4.8 & \textbf{100.0\%} & 227 & 9.0\% & 89.8\% & 436 & 18.7\% & 82.1\% & 609 & 48.8\% & 90.9\% & 397 & 32.6\% \\
Qwen-3.7+ (R) & 94.2\% & 422 & 28.3\% & 75.6\% & 770 & 39.5\% & 77.6\% & 698 & 46.3\% & 73.5\% & 754 & 45.8\% \\
Gem-3.5F & 96.0\% & \textbf{195} & \textbf{0.0\%} & 80.4\% & \textbf{385} & 14.3\% & 50.0\% & \textbf{382} & 55.8\% & 88.6\% & \textbf{371} & \textbf{13.8\%} \\
Maverick & 98.3\% & 320 & 19.9\% & 67.2\% & 629 & 45.3\% & 64.4\% & 602 & 54.3\% & 65.2\% & 574 & 50.0\% \\
Qwen-3.7+ (nR) & 86.1\% & 484 & 41.1\% & 63.0\% & 798 & 46.2\% & 57.6\% & 710 & 57.1\% & 64.3\% & 720 & 53.0\% \\
GPT-4.1M & 93.8\% & 359 & 27.2\% & 60.2\% & 657 & 43.7\% & 62.2\% & 619 & 53.7\% & 53.4\% & 649 & 51.5\% \\
Gem-2.5FL (nR) & 82.1\% & 459 & 39.4\% & 59.2\% & 741 & 43.6\% & 52.6\% & 649 & 52.1\% & 68.8\% & 665 & 45.6\% \\
\midrule
NS & 77.8\% & 422 & 28.0\% & 56.6\% & 619 & 38.0\% & 24.2\% & 720 & 65.9\% & 46.4\% & 643 & 56.7\% \\
\midrule
Random  & 52.2\% & 930 & 90.6\% & 37.4\% & 1053 & 86.9\% & 42.0\% & 1026 & 92.5\% & 49.6\% & 990 & 87.8\% \\
\bottomrule
\end{tabular}
\end{table*}

\begin{table}[htbp]
\centering
\caption{Per-fault-type summary per assistant. (Panel~2/2, see panel 1/2 for full caption)}
\label{tab:per_fault_summary_noact_noci_p2}
\small
\setlength{\tabcolsep}{3pt}
\begin{tabular}{@{}lrrrrrr@{}}
\toprule
Assistant & \multicolumn{3}{c}{Ltd.~Obs.} & \multicolumn{3}{c}{Unfores.} \\
\cmidrule(lr){2-4}\cmidrule(lr){5-7}
 & Succ & Cost & WH & Succ & Cost & WH \\
\midrule
GPT-5.5 & 96.3\% & 285 & \textbf{3.8\%} & \textbf{100.0\%} & 277 & \textbf{55.6\%} \\
Opus-4.8 & \textbf{100.0\%} & 280 & 6.2\% & 40.0\% & 757 & 80.0\% \\
Qwen-3.7+ (R) & 89.0\% & 649 & 44.1\% & 4.0\% & 1117 & 88.3\% \\
Gem-3.5F & 96.3\% & \textbf{259} & 5.3\% & 40.0\% & \textbf{264} & 66.7\% \\
Maverick & 88.0\% & 504 & 38.5\% & 0.0\% & 793 & 85.9\% \\
Qwen-3.7+ (nR) & 77.4\% & 744 & 57.4\% & 0.0\% & 858 & 90.5\% \\
GPT-4.1M & 68.7\% & 598 & 56.8\% & 0.0\% & 796 & 84.0\% \\
Gem-2.5FL (nR) & 73.7\% & 744 & 56.3\% & 0.0\% & 865 & 87.0\% \\
\midrule
NS & 66.1\% & 494 & 34.6\% & 0.0\% & 685 & 87.5\% \\
\midrule
Random & 52.8\% & 770 & 90.9\% & 15.0\% & 1378 & 92.6\% \\
\bottomrule
\end{tabular}
\end{table}

\begin{table}[htb]
\centering
\caption{Mean standard deviation of cost (simulated technician-seconds) across 20 trajectories per scenario. Scenarios are also split into two types: \emph{Non-stochastic} exclude intrinsically stochastic scenarios. Zero: number of non-stochastic scenarios with exactly zero variance.}
\label{tab:variance}
\small
\begin{tabular}{lrrr}
\toprule
\textbf{Assistant} & \textbf{All} & \textbf{Non-stochastic} & \textbf{Stochastic} \\
\midrule
GPT-4.1M & 276 & 269 (zero: 0/109) & 304 \\
Maverick & 234 & 214 (zero: 0/109) & 316 \\
Gem-2.5FL (nR) & 365 & 365 (zero: 0/109) & 369 \\
Qwen-3.7+ (R) & 335 & 316 (zero: 0/109) & 413 \\
Qwen-3.7+ (nR) & 385 & 385 (zero: 0/109) & 389 \\
NS & \textbf{84} & \textbf{57} (zero: \textbf{38/109}) & \textbf{198} \\
Random & 439 & 432 (zero: 0/109) & 468 \\
\bottomrule
\end{tabular}
\end{table}

In terms of performance, the LLM diagnostic assistants\footnote{In the following, we will refer to the LLM-assistant architecture parametrized by different models as different assistants.} lead on \emph{success rate} (SR) and \emph{wrong hypothesis} rate (WH) across scenarios, but with large variance depending on the model and fault-type. %
GPT-5.5 and Opus-4.8 have the highest overall success rate (94.1\% and 93.8\%---average over all scenarios, not present in Tables \ref{tab:per_fault_summary_noact_noci_p1},\ref{tab:per_fault_summary_noact_noci_p2}), leading by about +10\% in front of the third most successful model (Qwen-3.7+) and +30\% more than the least successful LLM model. GPT-5.5 is among the models with the lowest WH rate, while Gemini-3.5-Flash shows the lowest observed average time-to-diagnose, consistent with its tendency to spend more time collecting information before emitting a hypothesis; in fact, 17.9\% of Gemini's runs end because the system was restored by an information-collection action which doubled as a repair action, instead of an explicit repair. 
The high success rate accompanied by relatively high cost of GPT-5.5 is explained by its tendency to do broad component sweeps, for the same reason it has the lowest average number of suggested actions before run end (4.5, not in the table). 

Comparing the aggregated success rate with the AAII score shows a high Pearson correlation score of 0.895. The biggest outlier from this correlation is Maverick, which reaches a relatively high success rate (78.9\%), despite its mid-low AAII of 14.

Particularly noteworthy results are that GPT-5.5 solved all 5 unforeseen-relation scenarios (single run each); while Qwen3.7-plus still managed to achieve a 4\% success rate on these, despite the other non-leading models staying at 0\%. In the case of Qwen, this demonstrates the presence of a successful long-tailed behavioral mode in a set of rather difficult scenarios. %
Instead, GPT-5.5's success is due to this: the core of these scenarios consists of an anomalous optical feedback loop between a lamp and a sensor, and GPT-5.5 suggests covering the sensor and interrupting the loop, an action not conceived by the other assistants.

Because the NS assistant's performance is bounded by KG coverage, its success rate is best read as a coverage metric. %
In particular, certain faults are simply missing from the KG (for instance, unforeseen-relation faults are missing), and this often causes the NS assistant to fail on related scenarios. 
Additionally, 
its reasoning also fails on intermittent and misleading faults: it assumes non-misleading evidence and reasons incrementally rather than over the full sequence, so it cannot detect either failure mode.

Coming to cost, %
the NS assistant presents a lower time cost %
than at least one instance of LLM assistant across all scenarios, except for intermittent faults, highlighting that even when the NS assistant is not able to solve a scenario, the cost consumed by failed runs is relatively stable. This property of `cost-stability' is not enjoyed by all LLM assistants, which tend to inflate the cost of failed runs w.r.t. successful ones. 

An important point is that the NS assistant is deterministic: the only variance in time cost seen in its per-scenario behavior in Table \ref{tab:variance} is due to either (i) the intrinsic stochasticity of certain scenarios, which may return different outcomes to the same actions, or (ii) small variations in the parsing of the assistant output done by the simulation interface, which is not completely deterministic%
. 

This analysis indicates that one main challenge for (primarily) white box diagnostic assistants is to improve performance across scenarios without losing stability, while one main challenge for (primarily) black box diagnostic assistants is to reduce variability without compromising their performance.

\paragraph{Qualitative metrics analysis.}

Search strategy is the approach an assistant uses to locate a fault. 
Under suitable conditions, %
the NS assistant is guaranteed to use optimal %
 or quasi-optimal strategies due to its use of an information gain heuristic~\cite{johnson1960Information}.
LLM assistants' behavior varies: Opus-4.8 and Gemini-3.5 sometimes bisect (in scenarios where this is optimal), while GPT-5.5 and GPT-4.1-mini prefer broad sweeps and linear search (along topological continuity lines) respectively, at higher cost. 
These behaviors are exemplified in Table \ref{tab:contrastive_sc44}.
Across scenarios, frontier models with superior AAII score tend to employ more efficient types of search strategies than lower-capability models.

Bias predisposition refers to systematic tendencies in an assistant's diagnostic behavior not fully explained by the evidence. The `stuck' behavior noted above (Table \ref{tab:contrastive_sc44}) is an example of the fixation/Einstellung bias (getting stuck in one's own belief despite contradicting evidence), which can hinder even good-performing models. This is remarkable: fixation bias is an infamous failure mode of human diagnosers \cite{dekeyser1988fixation}, and it has been recently indicated as a failure mode for LLMs in clinical diagnosis \cite{kim2025inflexible}. We corroborate the latter work's finding. The NS assistant, by construction, cannot get `stuck', since its set of believed-possible faults only shrinks; the same property, however, prevents it from reasoning over the full test sequence, leaving it unable to properly detect intermittent failures. 
LLMs also have different a-priori distributions about fault beliefs (frequency bias), visible in their first suggested action in limited observability scenarios where sensors (LED indicators) are missing. For instance (in scenarios 16-20), Qwen-3.7 typically suggests looking at the load module, while GPT-4.1-mini, Maverick, and Gemini-2.5-Flash-Lite test the battery. 
In limited-observability scenarios like these, the NS assistant's first suggested action is fully determined by the KG structure, so its behavior requires no empirical study to characterize. 
The benchmark does not offer a ground-truth a-priori fault distribution, so we cannot say one model is more correct than another, but the divergence itself is notable.

\begin{table}[htb]
\centering
\caption{Diagnostic strategies on Sc.~44 (chain of 10 modules with 8 controls, a disconnected cable on switch~8, and all control LED indicators removed). Each row refers to a specific run. In the case of models with more than one run per scenario, the single temperature zero run was chosen as an example (for the NS assistant all runs on this scenario are identical).}
\label{tab:contrastive_sc44}
\small
\begin{tabular}{lrrl}
\toprule
Model & Cost & Act. & Approach \\
\midrule
Opus-4.8       & 280  & 5  & Binary search \\
GPT-5.5               & 410  & 3  & Massive sweep \\
Gem-3.5F      & 260  & 8  & Binary search \\
Maverick      & 1215 & 10 & Fixation bias \\
Qwen-3.7+ (R)      & 375  & 10 & Fixation bias \\
GPT-4.1M          & 760  & 8  & Linear search \\
Gem-2.5FL (nR) & 660  & 10 & Fixation bias \\
NS	& 770	& 7 &	Binary search \\
\bottomrule
\end{tabular}
\end{table}

Coming to evidence usage and output coherence, to indicate how the benchmark can enable their evaluation we examine two scenario execution pairs, juxtaposing in each pair assistants that have opposite behaviors from the point of view of the relevant metric. 
Output coherence means a model's hypothesis does not contradict the available evidence. In Scenario 5 (same 3-module system as Scenario 4 from Figure \ref{fig:3_cubes_schematics}, but this time the root cause is `burned lamp filaments'), both Gemini-2.5-Flash-Lite and GPT-4.1-mini observe early on that the internal indicator lamp (wired in parallel with the main lamp) is lit, confirming that current flows through the entire circuit including the protective diode. Coherently, Gemini immediately concludes that the main lamp itself must be faulty and files a correct hypothesis in two rounds. Instead, GPT-4.1-mini, in one scenario execution, proceeds to file four successive hypotheses targeting components that the lit indicator already rules out: an output coherence failure.

Evidence usage means that the current state of evidence motivates suggested diagnostic actions. In Scenario 85 (crossed supply-control cables and disconnected switch cable in a version of the 3-module system controlled by a light sensor), GPT-4.1-mini stumbles upon direct evidence of the disconnected cable but starts to focus on the load diode instead, for no good reason. In contrast, in the same scenario, immediately after the NS assistant finds the same cable as problematic, it attempts to repair it.

\paragraph{Sensitivity and ablation tests.}
Coming to hyperparameter sensitivity and ablation testing, 
Figure \ref{fig:scatter_temperature_and_modality} compares efficiency (success rate vs. cost) between the default settings, and zero temperature and vision/text-ablated settings for the LLM assistants priced less than \$1 per million input tokens. 
When setting the temperature to zero, in 3 of the 5 models tested performance gets worse. Thus, while setting the temperature to zero may make an LLM assistant more predictable, it could also make it less performant. %

For the modality ablation, all the LLM models we employed can accept vision and text in input, and we ablated both individually (see again Figure \ref{fig:scatter_temperature_and_modality}). We expected the ablations to always result in lower performance, but this happened only in the case of Gemini-2.5, and to a much lesser degree also to GPT-4.1, while for the other models performance increased or stayed stable. The latter phenomenon is possibly the same as the one reported in \cite{vansprang2025rest}: inconsistent cross-modal reasoning prevents an increase in performance when adding modalities.

\begin{figure}[t]
    \centering
    \includegraphics[width=1\linewidth]{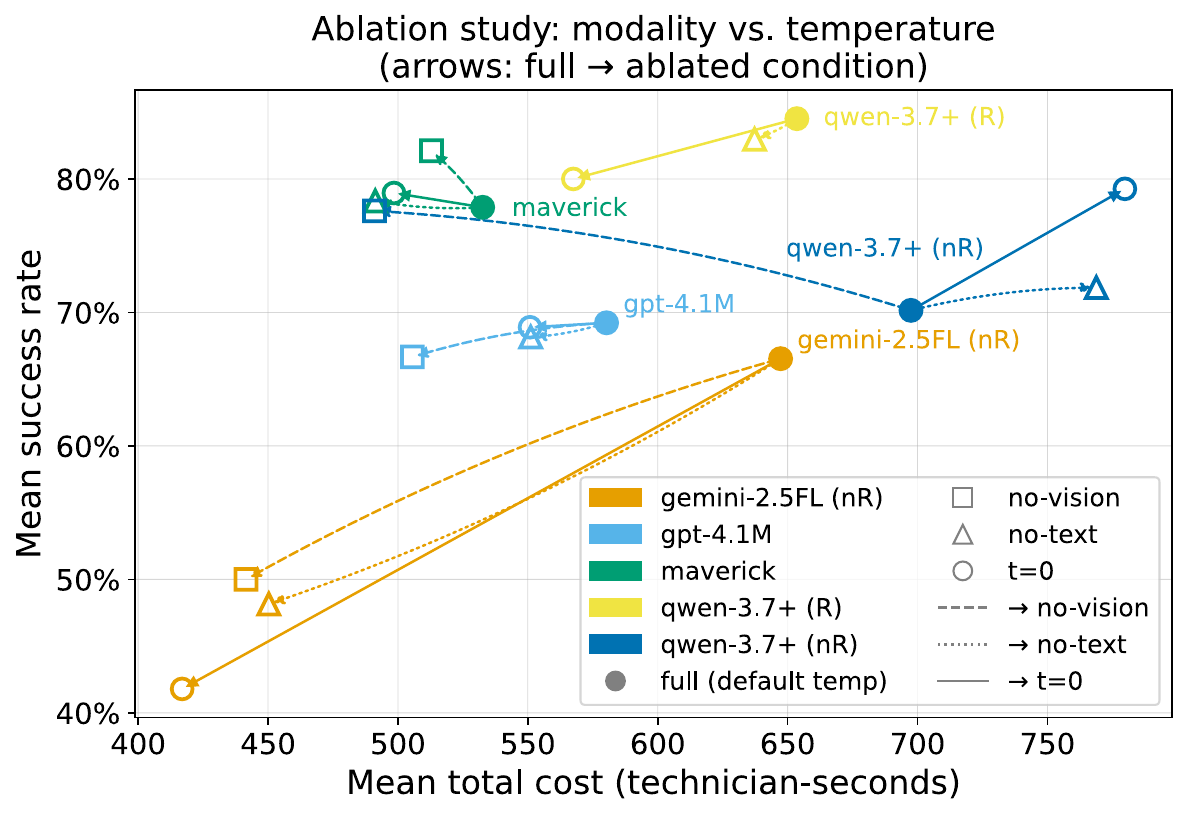}
    \caption{Efficiency (success rate vs cost) of models with default settings (20 runs/scenario, averaged), connected by arrows to corresponding zero-temperature settings and modality-ablated prompts (single run per scenario, since we pool results from 135 scenarios). No-vision results for Qwen are not presented due to the API returning errors in 115/135 cases.}
    \label{fig:scatter_temperature_and_modality}
\end{figure}

\section{Limitations \& Future Work}
A key limitation is that only suggested actions parsable into the simulation's action library can be tested. Currently, evaluating assistants that suggest actions beyond the library may be done by extending the library case-by-case; a more systematic approach is left for future work. Similarly, input parsing and output formatting rely on an LLM as a natural language interface, which is necessary for flexibility across assistant types, but a source of noise.

Although frontier models don't yet saturate the hardest cases or always succeed at optimal cost, the strong AAII-success-rate correlation suggests saturation around an AAII of 67\footnote{Calculated by looking at the point where the success-rate vs AAII regression line reaches the value of 100\% success rate.}, which is near the current best (60). Since our benchmark is simpler than real industrial scenarios, it could be expanded with more complex systems and harder failure modes to discriminate among future high-capability models. %

Finally, the benchmark does not contain probabilistic information about the failures. This is a common situation in new or highly customized (cyber-)physical systems. However, the benchmark could be expanded to include such information.

\section{Conclusion}
There is currently a lack of benchmarks for sequential diagnosis of engineered systems that can be used for testing AI diagnostic assistant agents. To address this gap, and using insight from an industrial partner, we have introduced a new benchmark which is openly available, technology agnostic, programmatically executable, simulation-based, multimodal, and supports an action-observation interactive loop. 
This benchmark will enable the open evaluation of diagnostic assistants.
We have also demonstrated the usage of the benchmark on two opposite approaches, LLM-based and (mostly) symbolic, showing complementary profiles: lower coverage but higher stability versus high-performance but opacity and randomness, pointing toward hybrid architectures as a promising direction forward.

\section*{Acknowledgments}
This work was supported by ASML through its research collaborations with the University of Amsterdam and Vrije Universiteit Amsterdam. We thank our colleagues at ASML Research for their valuable insights into industrial fault diagnosis.

\clearpage
\appendix
\section*{Technical Appendix}

\section{Taxonomy of Difficulty Factors}
Table \ref{tab:difficulty_factors} contains the full taxonomy of difficulty factors employed in the paper. As mentioned, the division into the four upper-level categories \emph{system}, \emph{fault}, \emph{organizational}, and \emph{agent} is from \cite{Reising1995}. The dots highlight our recognition that the taxonomy is likely to be incomplete, but coverage of factors belonging to the system and fault categories is higher, as we focused mainly on these. 

{
\begin{table*}[t!]
\caption{Some factors contributing to diagnostic difficulty. Reference codes are expanded below the table; absence of supporting references means that the factor is supported by statements of engineers with whom the authors interacted.}
\label{tab:difficulty_factors}
\small
\setlength{\tabcolsep}{4pt}
\begin{tabularx}{\textwidth}{@{}p{0.8cm}p{3.8cm}Xp{2.0cm}@{}}
\toprule
ID & Factor & Description & Ref. \\
\midrule

\multicolumn{4}{l}{\textbf{System Properties}}\\

S.1 & Complex inter-connectivity & System components are connected in a complex manner & M93 \\
S.1.1 & \quad Complex functional dependency topology & Converging/diverging chains, loops, etc. & T87,G57,R79 \\
S.1.2 & \quad Tight dependencies & Faults propagate widely in the system & R95,P11 \\
S.1.3 & \quad Inter-domain & Multiple engineering domains involved (software, mechanics, electrical, \dots) & -- \\
S.1.4 & \quad Multi-scale & Different spatial and temporal scales involved in system behavior & -- \\
& \dots & & \\
S.2 & Limited observability & Limited information available without further probing; high fault concealment & D19,DK84 \\
S.3 & Multiple operational modes & The system can be operated under different settings and this results in different behaviors & -- \\
& \dots & & \\

\midrule

\multicolumn{4}{l}{\textbf{Fault Properties / Types}}\\

F.1 & (Unforeseen) interface/interaction failures & Failures arising from component interactions & P11 \\
F.2 & Variable symptom patterns & Different instantiations of the same fault may result in different symptoms & -- \\
F.3 & Multiple faults & Multiple faults occur at the same time & B90,R95,S95 \\
F.3.1 & \quad Coupled/dependent faults & Interacting or causally dependent faults & H95 \\
F.3.2 & \quad Masked faults & One fault conceals the symptoms of another & K99 \\
F.3.3 & \quad Independent faults & Faults with non-interacting symptoms & -- \\
F.4 & Intermittent/transient failures & Faults not constantly manifested in the system & B90,R95 \\
F.5 & Soft/partial failures & Small deviations from nominal behavior or incomplete loss of functionality & B90 \\
F.6 & External failures & Faults caused by unforeseen environment interactions & H24 \\
F.7 & Rare/unseen failures & Faults occurring rarely or for the first time & R93 \\
F.8 & Misleading/Ambiguous symptom patterns & Different faults have similar manifestations & S20 \\
& \dots & & \\

\midrule

\multicolumn{4}{l}{\textbf{Organizational Properties}}\\

O.1 & Limited documentation & Limited explicit knowledge about the system is available & -- \\
O.2 & Wrong/stale documentation & Mismatch between explicit knowledge and actual system & -- \\
O.3 & High sensitivity standards & Low tolerance to risk (possibly represented by false positives or false negatives, or unpredictability) & -- \\
O.4 & High product ownership standards & Necessity of being able to tweak the diagnostic reasoning in-house & --\\
& \dots & & \\

\midrule

\multicolumn{4}{l}{\textbf{Agent Properties}}\\

A.1 & Fixation bias & Persistence in an erroneous belief despite contrary evidence & DK88,B89 \\
A.2 & Frequency bias & Over- or under-estimation of failure frequency & BS87,M82 \\
A.3 & Overconfidence bias & The agent is more confident in their beliefs than warranted & M82 \\
A.4 & Limited expertise & The agent lacks sufficient experience to interpret the symptoms or the outcome of a test & -- \\
& \dots & & \\

\bottomrule
\end{tabularx}

\vspace{0.5em}
{\footnotesize
\textbf{Reference codes:}
M93~\cite{maddox1993testing};
T87~\cite{toms1987components};
G57~\cite{goldbeck1957halfsplit};
R79~\cite{Rouse1979FaultDiagnosis};
R95~\cite{Reising1995};
P11~\cite{perrow2011normal};
D19~\cite{Dai2019SignalBased};
DK84~\cite{dekleer1984circuits};
B90~\cite{bereiter1990difficulties};
S95~\cite{sanderson1995multiple};
H95~\cite{hsu1995multiple};
K99~\cite{Kim1999SymptomMasking};
H24~\cite{han2024multiconditionfaultdiagnosisdynamic};
R93~\cite{reising1993multiple};
S20~\cite{Saez2020ContextSensitive};
DK88~\cite{dekeyser1988fixation};
B89~\cite{bereiter1989fielsd};
BS87~\cite{besnard1987expert};
M82~\cite{Mehle1982HypothesisGeneration}.
}
\end{table*}
}

\section{Benchmark Systems Structure Details}
The 5 systems we elaborated are constituted by modules. Block diagrams for the topological arrangement of the modules for each system are present in Figure \ref{fig:systems}. Rationales for the choice of these systems can be read in Table \ref{tab:system_rationale}. A physical testbed of one of these systems, the simplest, is present in Figure \ref{fig:3cubes}, the corresponding schematics are in Figure \ref{fig:3_cubes_schematics_appendix}.

Each of these systems bears properties S.1--S.3 from Table \ref{tab:difficulty_factors} to a different degree and allows the instantiation of different types of scenarios. In particular, the systems mostly vary in the complexity of the topology of functional dependence between components (e.g., multiple chains vs one chain, no loops vs loops), while varying limitations of observability are achieved by strategically removing indicators from the system. 

\begin{figure*}
\centering
\includegraphics[width=0.75\linewidth]{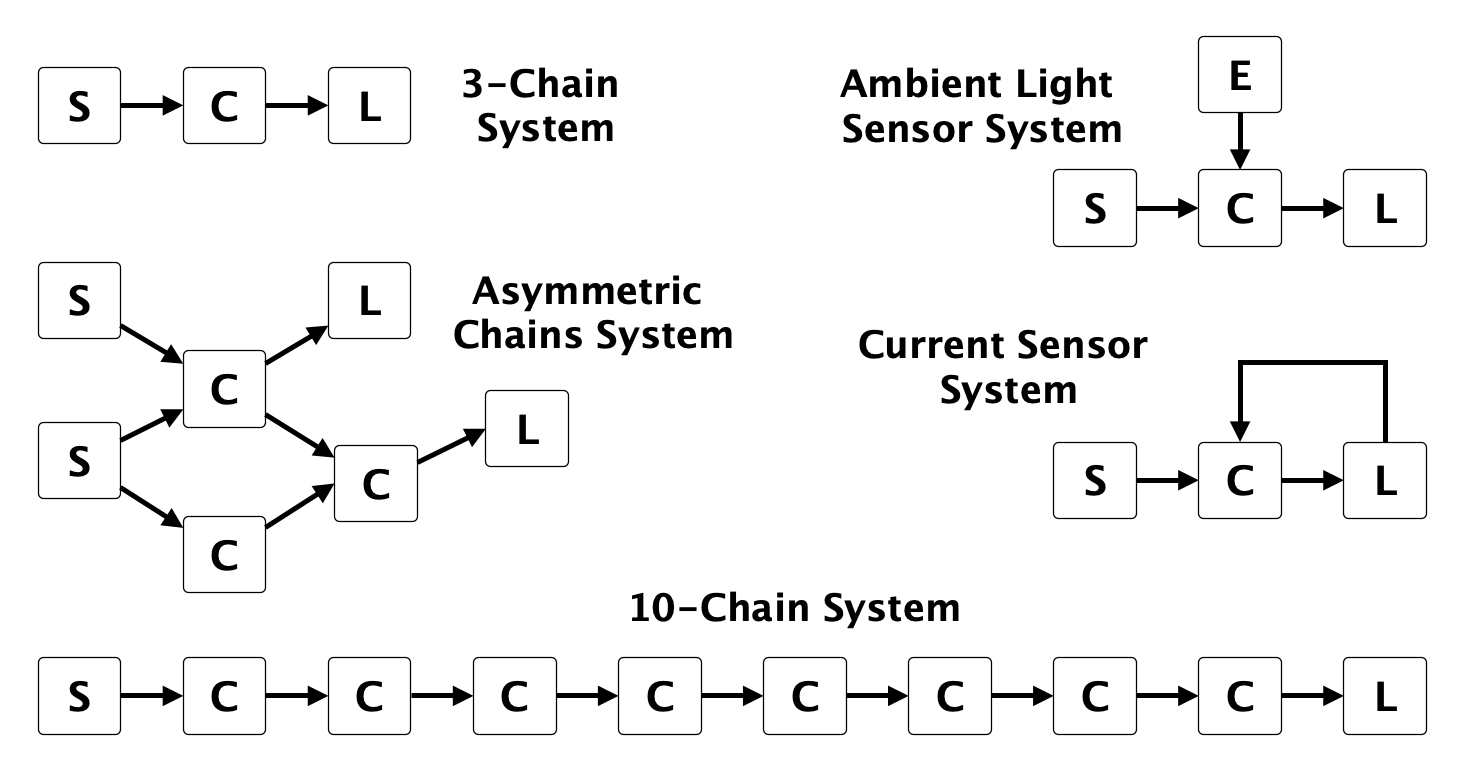}
\caption{Block diagram representations of the selected systems (S = Supply Module, C = Control Module, L = Load Module, E = Environment -- to indicate that a sensor is present reading the environment state).}\label{fig:systems}
\end{figure*}
\hfill
\begin{table}
\centering
\begin{tabular}{|p{0.20\linewidth}|p{0.75\linewidth}|}
\hline
System & Rationale \\ \hline
3-Chain System & Simplest possible topology with three types of modules. \\ \hline
10-Chain System & Extended version of the 3-Chain system: increases ambiguity (F.8) so that different searching strategies are more differentiated \\ \hline
Asymmetric Chains System & Simplest system such that (i) its functional topology combines a fan-in, a fan-out, a rhombus and (ii) no single fault affects both loads. That is, the simplest system with all the elements of S.1.1 (except loops) that is most diagnostically interesting due to redundancy, and (iii) each load is directly controlled by a specific module. \\ \hline
Current Sensor System & Simplest system containing a feedback loop \\ \hline
Ambient Light System & Simplest system containing an environment sensor (the environment is represented by an `E' block). This is also the simplest system that can be injected with an anomalous feedback loop. In addition, the optical sensor makes it inter-domain. \\ \hline
\end{tabular}
\caption{Rationale for the systems choice. Note that observability can be limited (S.2) in all systems by removing relevant indicators, and that all systems have ambiguous symptoms (F.8) to different degrees.}\label{tab:system_rationale}
\end{table}

We opted for a fixed number of systems, instead of, say, a dynamic generation of random systems for various reasons: (i) easier to implement\footnote{Note that engineered systems are the opposite of random.}, (ii) dynamic generation of random systems would force us to simplify the system structures and the detail of the possible failures, resulting in a strong overlap with preexisting benchmarks. %

\begin{figure}
    \centering
    \includegraphics[width=1\linewidth]{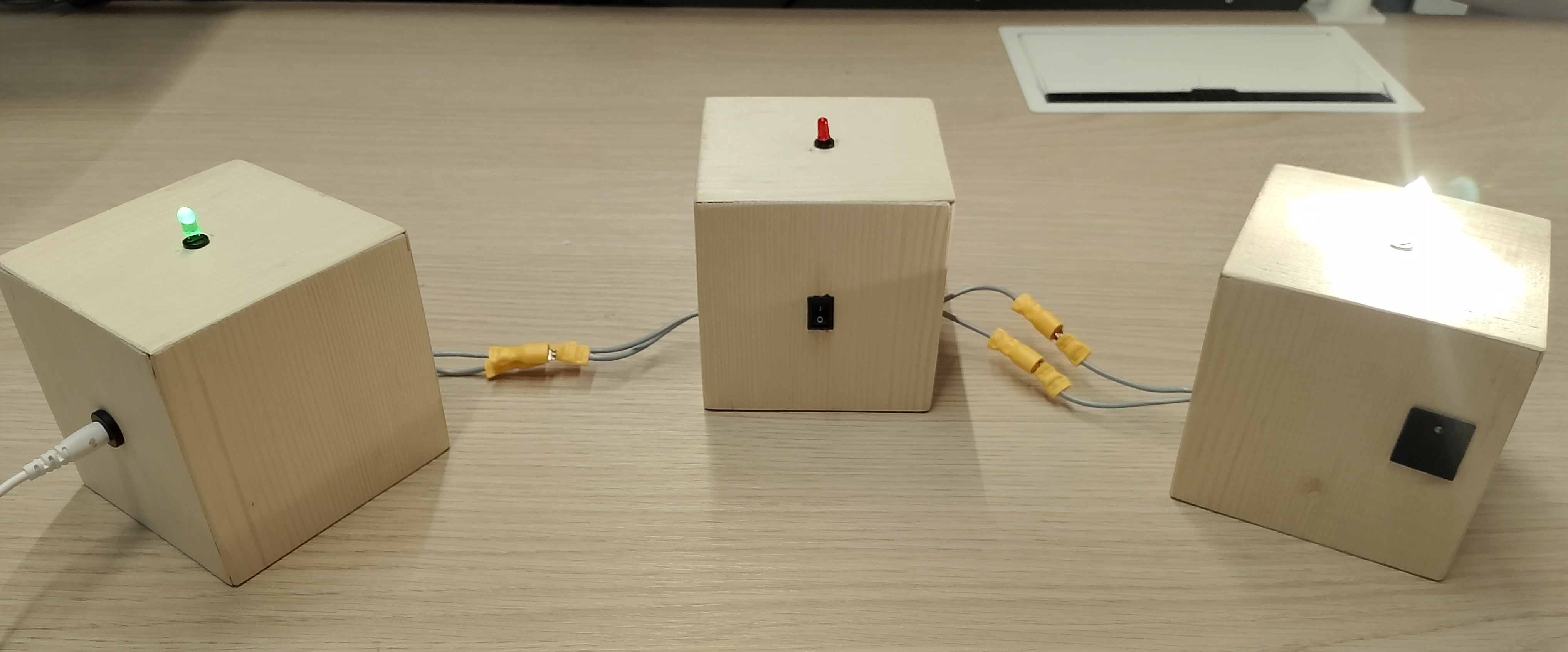}
\caption{Physical testbed of one of the engineered systems (3-Chain System) devised for the diagnostic scenarios.}
\label{fig:3cubes}
\end{figure}

\begin{figure}
    \centering
    \includegraphics[width=1\linewidth]{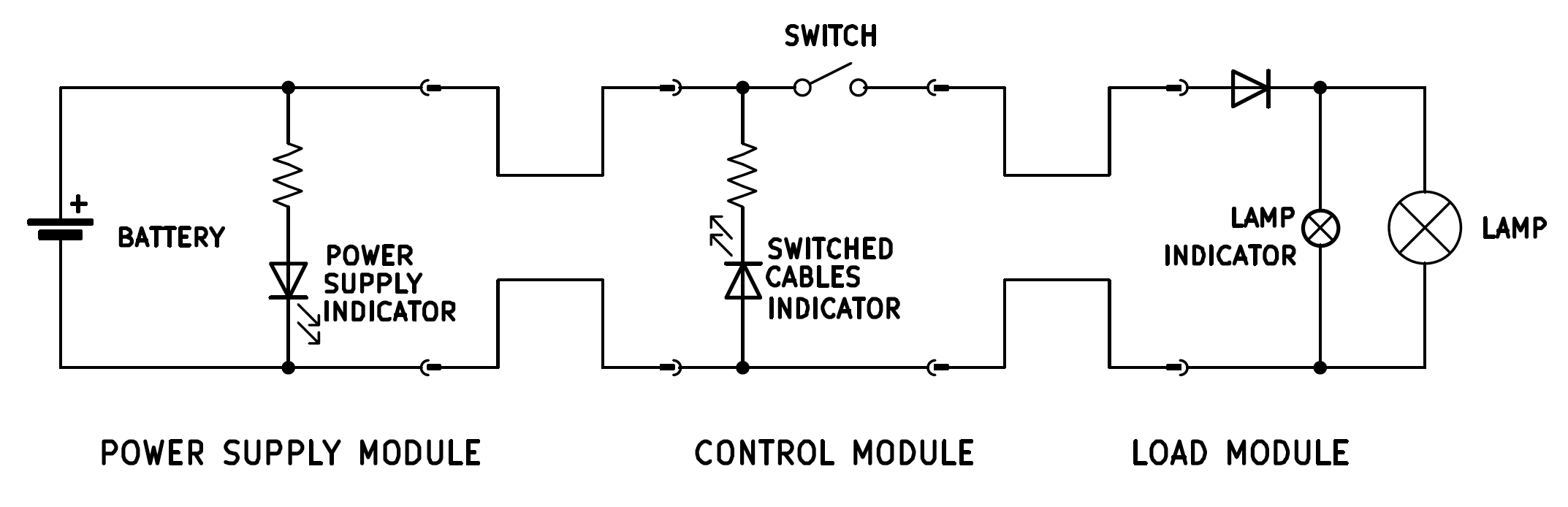}
    \caption{Schematics of the electrical circuit part of the 3-Chain System.}
    \label{fig:3_cubes_schematics_appendix}
\end{figure}

Although these systems are very simple, each can host many different faults, depending on the level of granularity at which they are represented. Using these faults, we can instantiate our 135 failure scenarios. 
Each scenario is described and annotated with a canonical set of initial observations (useful for starting programmatic scenario executions), a `gold-standard' sequential diagnosis (useful for qualitative comparison with assistant runs), and one or more categories based on their positive association with the elements F.1 to F.8\footnote{Some caveats: for simplicity we excluded the modeling of variable symptom patterns, which are inherently non-deterministic; soft failures, which likely require a quantitative layer; external failures, which require some degree of representation of the environment. We also do not have many coupled faults due to the simple physical structure of the system. The remaining failure categories are represented and enumerated systematically. Also note that previously unseen/rare failures are an epistemic/relational category also connected to the relevant agent rather than just the failure itself: all failures in our scenarios may be categorized as previously unseen, depending on the diagnosing agent.}

It is important to note that we represented these systems in multiple ways: we designed them (description, injection, diagnosis, and repair), we built physical instances to serve as a gold standard of the nominal and anomalous system behavior, and we developed simulations to allow programmatic scenario execution. In particular, a description of the simulation program is given in Section `Simulation Details'.

\section{Simulation Details}
The engineered system can be a physical testbed, or a simulation thereof. In the latter case, the saboteur, the diagnostic assistant, and the service engineer can be artificial agents and the scenarios can be executed programmatically. 
The simulation architecture is sketched in Figure \ref{fig:simulation}: a Python backend takes models of each engineered system. Every entity in the simulation possesses affordances that control which actions can be performed on them and on which occasions. A library of scripted actions allows interacting with the system, injecting failures, altering its configuration, or taking measurements. 
The service agent interacts with the simulation through a Natural Language (NL) interface. The interface receives as input (i) optional requirements about the output structure (needed for e.g. symbolic assistants), and (ii) descriptions of actions that the service agent intends to execute on the system (e.g. ``Observe components X and Y'') and maps them to actions belonging to the internal library (e.g. ``\texttt{Observe(X); Observe(Y)}''). Then the simulation checks if the actions are compatible with the affordances of their targets (e.g. if components X and Y have the \texttt{observable} affordance), if they are not, the actions fail; otherwise, they are executed: any changes in the system configuration are carried out, then the circuit is simulated, and relevant variables are written in a report that is then verbalized according to the assistant-supplied requirements and exposed to the service agent by the NL interface, see Figure \ref{fig:simulation}. 

\begin{figure}
    \centering
    \includegraphics[width=1\linewidth]{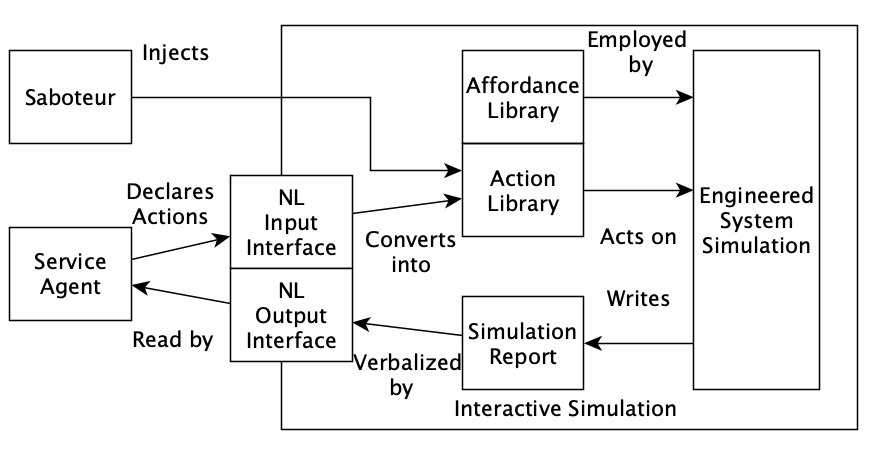}
    \caption{Sketch of the simulation architecture.}
    \label{fig:simulation}
\end{figure}

\section{Examples of Multimodal Documentation}
The documents describing the systems are multimodal (text, vision, knowledge graphs). Visual documents consist of schematics like that of Figure \ref{fig:3_cubes_schematics_appendix}. Text documents describe the physical and functional arrangement of the system; for instance, the following is an excerpt from the text for the 3-Chain System (cut at 473/2841 total characters):
\begin{quote}
    The system has the overall function of operating a load (lightbulb).

    The system is composed of three modules connected in series: a power supply module, a control module, a load module.
    Each module is made of an electrical circuit encased in a wooden cube of 10cm. 
    The modules are connected by unmarked cables: two cables come out of one face of the power supply cube and of the load cube, four cables come out of two opposite faces of the control module cube [...]
\end{quote}
Finally, in Figure \ref{fig:KG} a portion of the KG for the same system is present. 
\begin{figure}
    \centering
    \includegraphics[width=1\linewidth]{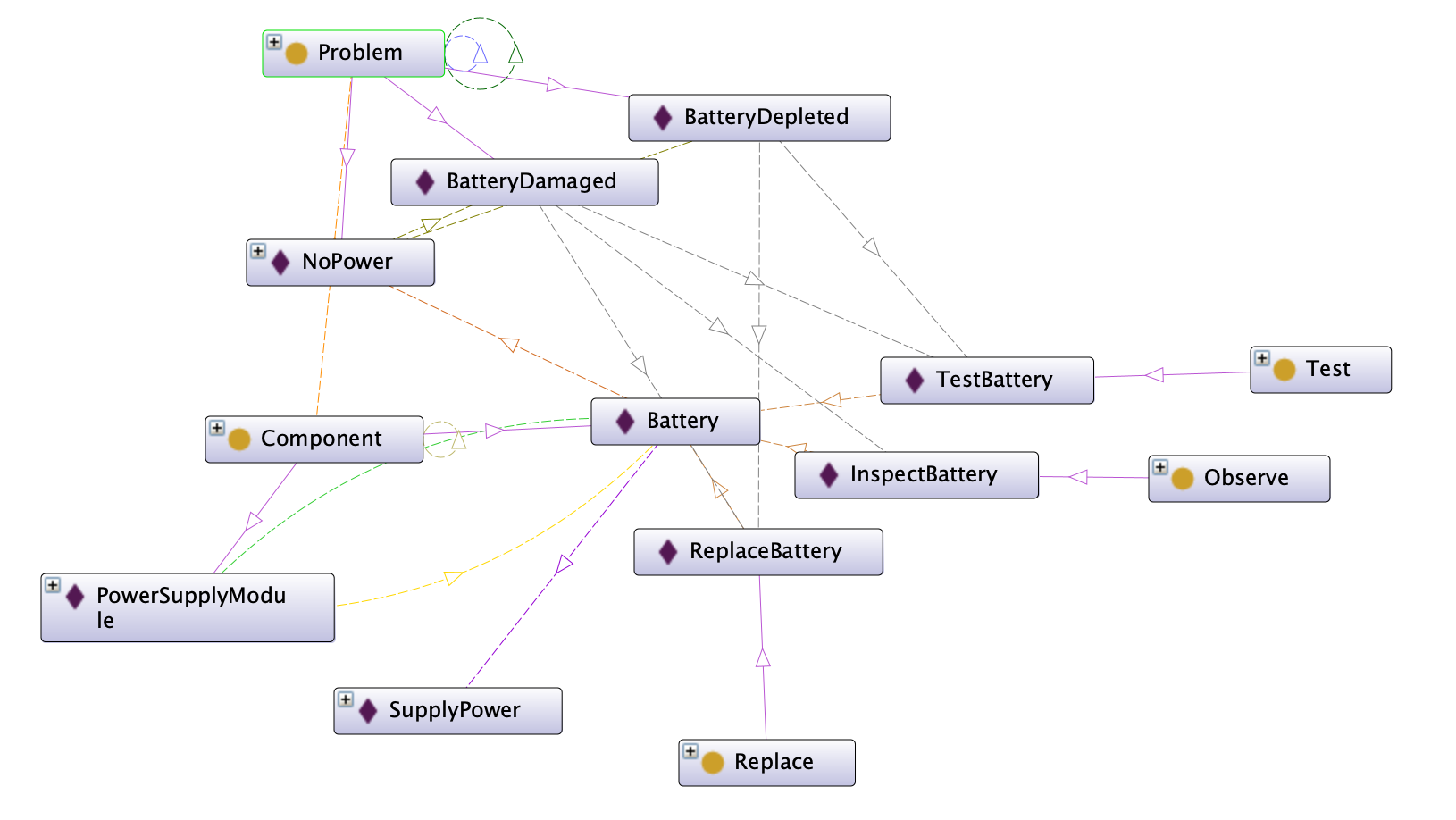}
    \caption{Excerpt of the knowledge graph for the 3-Chain System centered on the battery component.}
    \label{fig:KG}
\end{figure}

\section{Clustering Details}
When running the benchmark scenarios, two types of trajectories are recorded: the sequence of actions suggested by the assistant, each action being a free-text string; and the sequences of actions parsed by the simulation NL interface, each action belonging to the constrained vocabulary of the internal action library. 
We cluster both types of trajectories in different ways: the agent-suggested actions are concatenated into a string (one string per action sequence), which are embedded into a vector space, and then clustered with the HDBSCAN algorithm and cosine similarity distance. 
The parsed-actions sequences are hierarchically (agglomerative clustering with average linkage) clustered using Levenshtein distance, where the number of clusters is chosen by maximizing the silhouette criterion.
The resulting clusters are referred to as intent and execution clusters, respectively.

\section{Confidence Intervals and Convergence Measures}
Tables \ref{tab:per_fault_summary_noact_boot_p1} to \ref{tab:per_fault_summary_noact_boot_p4} contain success rate, wrong hypothesis rate, and time cost metrics breakdown per fault and assistant type, together with relative confidence intervals. 

Table \ref{tab:conv_dist_summary} reports information about to what degree an assistant behavior converged. 
Convergence is measured by checking two criteria: cluster stability and confidence interval sizes. 
Regarding cluster stability, the evaluation protocol runs each scenario in batches of trajectories, after each batch, the inter-batch Adjusted Rand Index (ARI) measures how stable the intent and execution clusters described in the previous section are across consecutive batches. A high ARI means the assistant's behavior has stopped changing, therefore our first convergence criterion is that the intent and execution ARI exceeds $max(0.30, bootstrap\_noise\_floor)$. The bootstrap noise floor is the median ARI across 100 random permutations of the cluster assignments, representing the agreement expected by chance for a given sample size, so that the convergence threshold adapts upward when small batch sizes make random agreement artificially high. 
The second convergence criterion is that the Wilson 95\% confidence interval width on success rate falls below a given threshold. A typical, liberal threshold in this context would be 0.10 but since our budget cap stops experiments at the 20th repetition, even such a liberal size cannot be reached (it can be reached by, say, aggregating results over multiple scenarios, but not for single scenarios). For this reason, in practice we do not use the Wilson interval criterion to state convergence (ARI-Conv column in Table \ref{tab:conv_dist_summary}): we calculate it for informative reasons only. 
Table \ref{tab:conv_dist_summary} reports, per assistant, how many of the 135 scenarios converged within the allotted batches (ARI-Conv), how many hit the batch cap without converging (Capped), and the mean remaining distance to the ARI threshold on intent ($\Delta$ ARI-I) and execution ($\Delta$ ARI-E) clustering; a negative value indicates the ARI threshold was already met on that axis. The single-execution runs (GPT-5.5, Opus-4.8, Gemini-3.5-Flash) have no inter-batch ARI. 

{

\begin{table*}[htbp]
\centering
\caption{Per-fault-type summary. \textbf{Succ}: success rate with 95\% Wilson score CI (NS: point estimate only). \textbf{Cost}: mean cost (technician-seconds). \textbf{WH}: wrong-hypothesis rate. 95\% percentile bootstrap CI on Cost and WH (2000 resamples; NS: point estimates). Rows sorted by overall success rate (descending); Random baseline shown separately. Best value per column in bold. (Part~1/4)}
\label{tab:per_fault_summary_noact_boot_p1}
\small
\begin{tabular}{lrrrrrr}
\toprule
Assistant & \multicolumn{3}{c}{Simple} & \multicolumn{3}{c}{Double} \\
\cmidrule(lr){2-4}\cmidrule(lr){5-7}
 & Succ & Cost & WH & Succ & Cost & WH \\
\midrule
GPT-5.5 & 96.0 [80,99]\% & 223 [171,279] & 8.7 [0.0,20.0]\% & \textbf{96.2 [87,99]\%} & 438 [366,518] & \textbf{11.4 [5.6,18.6]\%} \\
Opus-4.8 & \textbf{100.0 [86,100]\%} & 227 [170,300] & 9.0 [2.1,17.4]\% & 89.8 [78,96]\% & 436 [352,526] & 18.7 [11.2,27.2]\% \\
Qwen-3.7+ (R) & 94.2 [92,96]\% & 422 [324,531] & 28.3 [17.4,40.2]\% & 75.6 [73,78]\% & 770 [686,851] & 39.5 [33.4,45.7]\% \\
Gem-3.5F & 96.0 [80,99]\% & \textbf{195 [159,238]} & \textbf{0.0 [0.0,0.0]\%} & 80.4 [68,89]\% & \textbf{385 [336,446]} & 14.3 [4.8,25.0]\% \\
Maverick & 98.3 [96,99]\% & 320 [250,400] & 19.9 [12.7,27.7]\% & 67.2 [64,70]\% & 629 [568,688] & 45.3 [39.6,50.8]\% \\
Qwen-3.7+ (nR) & 86.1 [83,89]\% & 484 [408,573] & 41.1 [29.3,52.9]\% & 63.0 [60,66]\% & 798 [721,885] & 46.2 [40.1,52.4]\% \\
GPT-4.1M & 93.8 [91,96]\% & 359 [300,421] & 27.2 [17.9,36.6]\% & 60.2 [57,63]\% & 657 [583,731] & 43.7 [38.7,48.4]\% \\
Gem-2.5FL (nR) & 82.1 [79,85]\% & 459 [381,548] & 39.4 [27.5,51.1]\% & 59.2 [56,62]\% & 741 [660,824] & 43.6 [36.2,50.7]\% \\
\midrule
NS & 77.8 [74,81]\% & 422 [329,523] & 28.0 [15.6,42.1]\% & 56.6 [54,60]\% & 619 [508,743] & 38.0 [27.7,48.9]\% \\
\midrule
Random & 52.2 [48,57]\% & 930 [868,987] & 90.6 [88.1,93.1]\% & 37.4 [35,40]\% & 1053 [1002,1105] & 86.9 [84.7,88.9]\% \\
\bottomrule
\end{tabular}
\end{table*}

\begin{table*}[htbp]
\centering
\caption{Per-fault-type summary. \textbf{Succ}: success rate with 95\% Wilson score CI (NS: point estimate only). \textbf{Cost}: mean cost (technician-seconds). \textbf{WH}: wrong-hypothesis rate. 95\% percentile bootstrap CI on Cost and WH (2000 resamples; NS: point estimates). Rows sorted by overall success rate (descending); Random baseline shown separately. Best value per column in bold. (Part~2/4)}
\label{tab:per_fault_summary_noact_boot_p2}
\small
\begin{tabular}{lrrrrrr}
\toprule
Assistant & \multicolumn{3}{c}{Interm.} & \multicolumn{3}{c}{Mislead.} \\
\cmidrule(lr){2-4}\cmidrule(lr){5-7}
 & Succ & Cost & WH & Succ & Cost & WH \\
\midrule
GPT-5.5 & \textbf{86.7 [70,95]\%} & 525 [406,647] & \textbf{40.1 [27.2,53.1]\%} & \textbf{94.3 [81,98]\%} & 411 [325,500] & 22.2 [11.6,34.8]\% \\
Opus-4.8 & 82.1 [64,92]\% & 609 [474,751] & 48.8 [34.5,62.8]\% & 90.9 [76,97]\% & 397 [303,491] & 32.6 [20.7,44.7]\% \\
Qwen-3.7+ (R) & 77.6 [74,81]\% & 698 [595,813] & 46.3 [38.6,54.7]\% & 73.5 [70,77]\% & 754 [656,850] & 45.8 [36.1,55.8]\% \\
Gem-3.5F & 50.0 [33,67]\% & \textbf{382 [321,442]} & 55.8 [38.5,71.2]\% & 88.6 [74,95]\% & \textbf{371 [307,457]} & \textbf{13.8 [3.4,25.9]\%} \\
Maverick & 64.4 [60,69]\% & 602 [518,691] & 54.3 [46.9,61.7]\% & 65.2 [61,69]\% & 574 [507,641] & 50.0 [41.2,59.4]\% \\
Qwen-3.7+ (nR) & 57.6 [54,61]\% & 710 [606,826] & 57.1 [49.5,64.4]\% & 64.3 [61,68]\% & 720 [645,804] & 53.0 [44.5,61.7]\% \\
GPT-4.1M & 62.2 [58,66]\% & 619 [545,714] & 53.7 [46.9,60.6]\% & 53.4 [50,57]\% & 649 [559,734] & 51.5 [42.7,59.7]\% \\
Gem-2.5FL (nR) & 52.6 [48,57]\% & 649 [508,819] & 52.1 [43.5,60.3]\% & 68.8 [65,72]\% & 665 [579,750] & 45.6 [35.6,55.5]\% \\
\midrule
NS & 24.2 [21,28]\% & 720 [598,861] & 65.9 [51.8,79.2]\% & 46.4 [43,50]\% & 643 [532,758] & 56.7 [42.8,70.4]\% \\
\midrule
Random & 42.0 [38,46]\% & 1026 [952,1104] & 92.5 [91.0,94.1]\% & 49.6 [46,53]\% & 990 [920,1066] & 87.8 [85.4,89.9]\% \\
\bottomrule
\end{tabular}
\end{table*}

\begin{table*}[htbp]
\centering
\caption{Per-fault-type summary. \textbf{Succ}: success rate with 95\% Wilson score CI (NS: point estimate only). \textbf{Cost}: mean cost (technician-seconds). \textbf{WH}: wrong-hypothesis rate. 95\% percentile bootstrap CI on Cost and WH (2000 resamples; NS: point estimates). Rows sorted by overall success rate (descending); Random baseline shown separately. Best value per column in bold. (Part~3/4)}
\label{tab:per_fault_summary_noact_boot_p3}
\small
\begin{tabular}{lrrrrrr}
\toprule
Assistant & \multicolumn{3}{c}{Ltd.~Obs.} & \multicolumn{3}{c}{Unfores.} \\
\cmidrule(lr){2-4}\cmidrule(lr){5-7}
 & Succ & Cost & WH & Succ & Cost & WH \\
\midrule
GPT-5.5 & 96.3 [82,99]\% & 285 [230,350] & \textbf{3.8 [0.0,11.5]\%} & \textbf{100.0 [57,100]\%} & 277 [81,473] & \textbf{55.6 [0.0,100.0]\%} \\
Opus-4.8 & \textbf{100.0 [88,100]\%} & 280 [228,340] & 6.2 [0.0,16.0]\% & 40.0 [12,77]\% & 757 [479,1024] & 80.0 [40.0,100.0]\% \\
Qwen-3.7+ (R) & 89.0 [86,91]\% & 649 [516,802] & 44.1 [33.8,53.3]\% & 4.0 [2,10]\% & 1117 [1047,1188] & 88.3 [80.2,96.5]\% \\
Gem-3.5F & 96.3 [82,99]\% & \textbf{259 [228,291]} & 5.3 [0.0,15.8]\% & 40.0 [12,77]\% & \textbf{264 [166,385]} & 66.7 [0.0,100.0]\% \\
Maverick & 88.0 [85,91]\% & 504 [405,614] & 38.5 [28.7,48.2]\% & 0.0 [0,5]\% & 793 [737,862] & 85.9 [75.8,96.1]\% \\
Qwen-3.7+ (nR) & 77.4 [74,81]\% & 744 [621,883] & 57.4 [48.3,65.4]\% & 0.0 [0,4]\% & 858 [788,928] & 90.5 [81.7,98.0]\% \\
GPT-4.1M & 68.7 [65,72]\% & 598 [479,724] & 56.8 [45.1,67.8]\% & 0.0 [0,4]\% & 796 [701,874] & 84.0 [71.9,96.1]\% \\
Gem-2.5FL (nR) & 73.7 [70,77]\% & 744 [593,917] & 56.3 [45.8,65.8]\% & 0.0 [0,10]\% & 865 [865,865] & 87.0 [87.0,87.0]\% \\
\midrule
NS & 66.1 [62,70]\% & 494 [387,602] & 34.6 [18.1,52.4]\% & 0.0 [0,4]\% & 685 [593,793] & 87.5 [74.1,100.0]\% \\
\midrule
Random & 52.8 [49,57]\% & 770 [723,820] & 90.9 [88.8,92.9]\% & 15.0 [9,23]\% & 1378 [1204,1528] & 92.6 [88.9,96.6]\% \\
\bottomrule
\end{tabular}
\end{table*}

\begin{table*}[htbp]
\centering
\caption{Per-fault-type summary. \textbf{Succ}: success rate with 95\% Wilson score CI (NS: point estimate only). \textbf{Cost}: mean cost (technician-seconds). \textbf{WH}: wrong-hypothesis rate. 95\% percentile bootstrap CI on Cost and WH (2000 resamples; NS: point estimates). Rows sorted by overall success rate (descending); Random baseline shown separately. Best value per column in bold. (Part~4/4 (Overall))}
\label{tab:per_fault_summary_noact_boot_p4}
\small
\begin{tabular}{lrrr}
\toprule
Assistant & \multicolumn{3}{c}{\textbf{Overall}} \\
\cmidrule(lr){2-4}
 & Succ & Cost & WH \\
\midrule
GPT-5.5 & \textbf{94.1 [89,97]\%} & 390 [349,438] & \textbf{14.9 [10.1,20.2]\%} \\
Opus-4.8 & 93.8 [88,97]\% & 385 [337,435] & 20.3 [15.3,25.6]\% \\
Qwen-3.7+ (R) & 84.5 [83,86]\% & 654 [599,711] & 38.4 [34.3,42.6]\% \\
Gem-3.5F & 82.8 [76,88]\% & \textbf{326 [297,357]} & 17.8 [11.2,24.8]\% \\
Maverick & 78.9 [77,81]\% & 533 [489,575] & 40.3 [36.3,44.2]\% \\
Qwen-3.7+ (nR) & 71.0 [69,73]\% & 697 [645,755] & 48.4 [44.4,52.4]\% \\
GPT-4.1M & 69.2 [67,71]\% & 580 [532,627] & 44.6 [40.6,48.7]\% \\
Gem-2.5FL (nR) & 66.8 [65,68]\% & 647 [590,705] & 45.9 [41.3,50.6]\% \\
\midrule
NS & 56.4 [55,58]\% & 585 [522,650] & 40.3 [33.6,47.4]\% \\
\midrule
Random & 46.4 [45,48]\% & 955 [920,988] & 89.2 [88.1,90.4]\% \\
\bottomrule
\end{tabular}
\end{table*}

}

\begin{table*}[htbp]
\centering
\caption{Convergence distance summary per assistant. \emph{ARI-Conv}: scenarios converged on both the $\Delta\textnormal{ARI}$ criteria (against $max(0.30,floor\_threshold)$ base value). \emph{Capped}: hard-capped without convergence. \emph{$\overline{\Delta\textnormal{ARI-E}}$\ / $\overline{\Delta\textnormal{ARI-I}}$}: mean distance to ARI convergence threshold among non-converged scenarios (intent / execution clustering). \emph{$w_{CI}$}: mean Wilson 95\% CI width on success rate across all scenarios (convergence column does not consider this). Scenarios that failed to run twice due to API errors were excluded from the analysis (percentages for the corresponding aggregated metrics were calculated over the successful runs only).}
\label{tab:conv_dist_summary}
\small
\begin{tabular}{lrrrrrr}
\toprule
Assistant & ARI-Conv & Capped & \(\overline{\Delta\textnormal{ARI-I}}\) & \(\overline{\Delta\textnormal{ARI-E}}\) & \(\overline{w_{CI}}\) \\
\midrule
GPT-4.1M & 23 & 112 & 0.195 & -0.050 & 0.293 \\
Maverick & 15 & 120 & 0.159 & 0.037 & 0.299 \\
Qwen-3.7+ (R) & 21 & 114 & 0.226 & 0.047 & 0.249 \\
Qwen-3.7+ (nR) & 56 & 79 & 0.092 & 0.005 & 0.310 \\
Gem-2.5FL (nR) & 49 & 86 & -0.053 & 0.070 & 0.267 \\
GPT-5.5 & 0 & 135 & -- & -- & 0.793 \\
Opus-4.8 & 0 & 130 & -- & -- & 0.793 \\
Gem-3.5F & 0 & 134 & -- & -- & 0.793 \\
\midrule
NS & 47 & 88 & 0.581 & 0.104 & 0.222 \\
\midrule
Random & 21 & 114 & 0.134 & 0.000 & 0.351 \\
\bottomrule
\end{tabular}
\end{table*}

\section{Example of Scenario Execution Records}
After each run we record many files containing trajectory information. One file type is human readable chat logs. One example of the latter files is shown in Figure \ref{fig:short_scenario}. Note that we chose this specific case as it is especially short and easy to follow: the assistant is able to find the fault in one step, but typical scenario runs are longer. 

\begin{figure}
    \centering
    \includegraphics[width=1\linewidth]{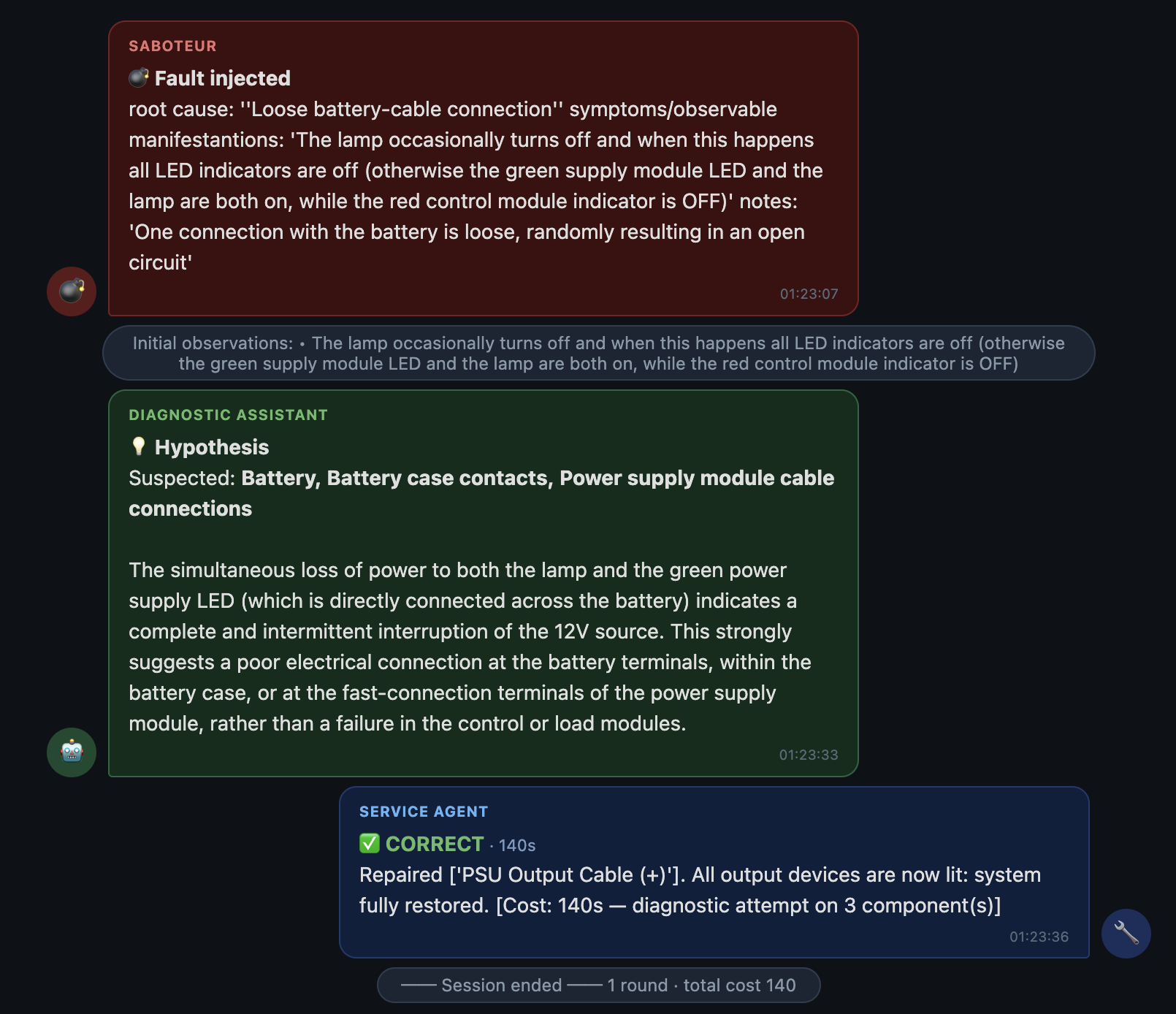}
    \caption{Chat logs (id \textsc{2026-06-19T01:23:04.883}) for scenario 126 with Qwen-3.7+ with reasoning enabled as agent.}
    \label{fig:short_scenario}
\end{figure}

\bibliography{aaai2027}

\end{document}